\documentclass{article}

\usepackage[preprint]{neurips_2026}

\usepackage[utf8]{inputenc} 
\usepackage[T1]{fontenc}    
\usepackage{hyperref}       
\usepackage{url}            
\usepackage{booktabs}       
\usepackage{amsfonts}       
\usepackage{amsmath}        
\usepackage{nicefrac}       
\usepackage{microtype}      
\usepackage{xcolor}         
\usepackage{graphicx}       

\title{Can the Confidence of a Small Model Be Trusted?\\
Comparing Confidence Estimators for \mbox{Closed-Book QA}}

\author{%
  Robert Williams \\
  The University of Texas at Austin \\
  \texttt{rgw@utexas.edu} \\
  \\
}

\begin{document}

\maketitle

\begin{abstract}
Small open language models are increasingly used on laptops and smartphones, where there is often no larger model or search engine available to verify an answer, so knowing when an answer can be trusted is important. The purpose of this study is to determine whether or not the confidence that a small model reports, or that can be calculated from the model itself, is informative enough to separate correct closed-book answers from incorrect ones. This study uses three sizes of Qwen3.5 (2B, 4B, 9B), run locally, and 952 held-out closed-book TriviaQA questions. Verbalized confidence, the baseline, was compared with two token-probability scores and with sampling agreement across ten samples using exact-string, whole-word containment, and Natural Language Inference (NLI) matching, along with Platt scaling, isotonic regression, and a logistic-regression combiner. Verbalized confidence proved to be nearly uninformative, because the models answered ``95'' or ``100'' on almost every question. As a result, Expected Calibration Error (ECE) ranged from 0.37 to 0.68 and the area under the ROC curve (AUROC) was only 0.59 to 0.67. Sequence probability and sampling agreement were far better calibrated, with ECE of approximately 0.04 to 0.10 and AUROC of approximately 0.82 to 0.89 at every model size. Accepting only the most confident half of the answers raised 4B accuracy from 46.7\% to between 76.7\% and 77.9\%, and 9B accuracy from 60.3\% to between 86.8\% and 91.2\% depending on the computed score. NLI-based matching repaired the surface-form failures of exact matching, such as ``Harrow'' versus ``Harrow School''; however, it was not significantly better than whole-word containment, which requires no additional model. Recalibration largely corrected the calibration error of verbalized confidence; however, it could not improve its ranking. Platt scaling made the already well-calibrated agreement scores worse, while isotonic regression was roughly neutral for them. Ultimately, sampling agreement with whole-word containment produced the lowest raw ECE at every model size, at no additional cost, which makes it the recommended default.
\end{abstract}

\section{Introduction}

Small open language models now run on laptops and phones, where there is often no larger model or search engine available to double-check the responses they generate. A model that gives an incorrect answer in the same manner as a correct one is difficult to use safely. However, a model that can use its confidence to avoid the answers it is most likely to get wrong can be far more valuable to the user. This only works if the confidence is informative, meaning that a higher confidence should correspond to a higher chance of being correct. Modern neural networks are often poorly calibrated \citep{guo2017calibration}, and although Large Language Models (LLMs) have been shown to estimate the probability that their own answers are correct \citep{kadavath2022language}, it is far less clear whether the same holds true for the small models that are most likely to be deployed on personal devices.

The intent of this study is to determine whether or not the confidence of a small model can be trusted, using closed-book trivia question answering and three sizes of Qwen3.5 (2B, 4B, 9B). Closed-book TriviaQA was selected because its gold answers come with accepted aliases, which makes correctness objective and inexpensive to determine without an LLM judge. To make this determination, four questions are addressed. The first is whether the confidence that a small model states is usable at all. The second is whether scores computed from its token probabilities or from the agreement among its own samples perform better. The third is whether matching sampled answers by meaning, using Natural Language Inference (NLI), improves agreement-based confidence over cheaper string matching. The fourth is whether post-hoc recalibration helps and whether confidence can be used to decide which answers should be accepted.

Every estimator outputs, for each question, a single probability that the model's whole greedy answer (temperature 0) is correct, rather than a score for each claim within the answer. The scored answer is always the greedy answer; the sampled answers are used only to estimate confidence and never change which answer is scored. Verbalized confidence, stated by the model in a separate reply to the same question, serves as the baseline, while the remaining estimators are computed from the model's output probabilities or from its samples.

The additional benefit of the study is that it makes three contributions. First, six confidence scores are compared side by side on small models, with bootstrap confidence intervals, recalibration fit on held-out data, and accept-versus-abstain curves. Second, a paired bootstrap shows that NLI-based matching repairs the surface-form errors of exact matching but is not significantly better than free whole-word containment, while containment ranks answers significantly better than exact matching for the 2B and 9B models. Finally, a hand audit shows that four of the 40 highest-confidence ``errors'' (10\%) were actually correct, and a note is included on duplicate question ids in the TriviaQA validation split, which would otherwise place 28 questions in both the calibration and test splits. Ultimately, sampling agreement with whole-word containment produced the lowest raw calibration error for every model size. Verbalized confidence proved to be the least informative signal.

\section{Background and related work}

A classifier is considered calibrated if, among the predictions made with confidence $p$, approximately a fraction $p$ are correct. \citet{guo2017calibration} found that modern neural networks, unlike those from a decade ago, are poorly calibrated, and that simple post-hoc corrections, such as temperature scaling, are surprisingly effective in practice. Expected calibration error (ECE) \citep{naeini2015obtaining} is computed with 10 equal-width confidence bins, using the binned form of \citet{guo2017calibration}. For the purposes of this study, Platt scaling \citep{platt1999probabilistic} and isotonic regression \citep{zadrozny2002transforming} were used as the post-hoc recalibration maps, as they are the standard parametric and non-parametric choices, respectively.

The question of whether language models can judge their own correctness has received considerable attention. \citet{kadavath2022language} found that large language models can estimate the probability that their own answers are correct, especially when the question is presented in a suitable format. For arithmetic questions, GPT-3 can also be fine-tuned to express its confidence in words \citep{lin2022teaching}; however, the evidence on how well verbalized confidence works more broadly is mixed. \citet{tian2023just} report that, for models fine-tuned with human feedback, verbalized confidence is often better calibrated than the model's own token probabilities, while \citet{xiong2024can} find that verbalized confidence tends to be overconfident and that measuring the consistency among multiple sampled responses helps to reduce this overconfidence.

Agreement among sampled outputs is the idea underlying self-consistency \citep{wang2023selfconsistency}, which selects the most consistent answer across many sampled reasoning paths. Semantic uncertainty \citep{kuhn2023semantic} also uses sampled answers to estimate uncertainty, grouping them according to their meaning, using bidirectional entailment, before measuring their spread, because different strings can express the same answer.

This study differs from prior work in several ways. Most of the studies above evaluate large or proprietary models, whereas this study focuses on small open models that can run on a personal device. Additionally, stated, probability-based, and sample-based confidence are compared side by side using the same data and metrics, and this study tests whether meaning-based matching actually outperforms cheaper string matching for agreement. Finally, it examines how much label and matcher noise affects the conclusions in the confident tail, where calibration claims are most sensitive.

\section{Data and materials}

Closed-book TriviaQA \citep{joshi2017triviaqa} serves as the basis for the analysis, using the validation split (called the development split by \citet{joshi2017triviaqa}) of the \texttt{rc.nocontext} configuration of the Hugging Face release, which contains no supporting documents. TriviaQA was selected because it provides accepted aliases for its gold answers (Wikipedia aliases for the large majority of them, about 93\% in the 200-question analysis of \citet{joshi2017triviaqa}), which makes correctness objective and inexpensive to determine without an LLM judge. A random sample of 1,500 questions was drawn using seed 42. The validation split of the Hugging Face release repeats some question ids, so only the first occurrence of each question id was kept, which left 1,441 unique questions. The first occurrences were then divided into 489 calibration questions, used only to fit recalibration and the combiner, and 952 test questions, which produce every reported number. Without this deduplication, 28 questions would have appeared in both the calibration and test splits.

The models selected were three sizes of Qwen3.5 \citep{qwen2026qwen35}: 2B (8-bit), 4B (4-bit), and 9B (OptiQ 4-bit). All three were run locally with MLX \citep{hannun2023mlx} on a MacBook Air M2, with thinking mode turned off so that answers stay short.

Two prompts were held constant across all three models. The answer prompt asks for a short answer only and was used for the greedy answer (temperature 0) and for ten additional samples at temperature 1.0, each seeded by its question and sample index so that it is reproducible in subsequent runs. The verbalized prompt asks for the answer together with a confidence from 0 to 100 in a fixed format.

An answer was considered correct if, after normalization (lowercasing and removing punctuation, articles, and extra whitespace), it equaled a gold alias or contained one as a whole-word span. Each alias was also matched with parenthetical text and any ``, suffix'' removed, so that ``Montreal, QC'' matches ``Montreal,'' and requiring whole words prevents false matches such as ``bread'' inside ``flatbread.'' To confirm that this matcher behaves as intended, it was validated against 100 random 4B answers labeled by hand, that had agreement in 99 of 100. The single disagreement was a spelling variant (``Edge Hill'' versus the alias ``Edgehill''), which the matcher marked incorrect. A known limitation is that range aliases, such as ``1471--1528,'' do not match a single year inside the range.

\section{Methods and research design}

\subsection{Confidence estimators}

Verbalized confidence was selected as the first estimator, as it serves as the required baseline and reflects how a user would most naturally ask a model how sure it is. The model was prompted to give an answer together with a confidence from 0 to 100, which was then divided by 100 to produce a probability. Replies that could not be parsed (2B: 83 of 1,441; 4B: 12 of 1,441; 9B: 7 of 1,441) were assigned an uninformative confidence of 0.5 rather than being removed, so that every estimator was evaluated on the same questions.

Token probability was selected next, as it is computed directly from the probabilities the model assigned to its greedy answer and therefore requires no additional generation. Two variants were used. The first is the geometric mean of the token probabilities, $\exp\big(\frac{1}{T}\sum_{t=1}^{T}\log p(y_t)\big)$, taken over the $T$ tokens of the greedy answer, and the second is the full sequence probability, $\exp\big(\sum_{t=1}^{T}\log p(y_t)\big)$. The geometric mean ignores the length of the answer, whereas the sequence probability penalizes longer answers, so the two variants were included to determine whether that difference affects calibration.

Sampling agreement was selected because it measures how stable the answer is across the model's own samples, rather than the probability of a single decoding path. The confidence is the fraction of the ten samples that are equivalent to the greedy answer under one of three definitions of equivalence. The first is exact equality of the normalized strings. The second is whole-word containment, in which a sample also matches if one normalized answer contains the other as a contiguous run of whole words. The third is Natural Language Inference (NLI), following the bidirectional entailment procedure of \citet{kuhn2023semantic}, in which a sample also matches if the strings ``Q: $q$ A: $a$'' for the two answers entail each other in both directions, as judged by the base-size DeBERTa-v3 model \citep{he2023debertav3} released by \citet{laurer2021deberta}, which is fine-tuned on MNLI \citep{williams2018broad}, an NLI version of FEVER \citep{thorne2018fever}, and ANLI \citep{nie2020adversarial}. The NLI model is run only when the normalized strings differ. The three variants were included because exact matching, while simple, treats answers that differ only in surface form as disagreement; NLI was therefore added to test whether matching by meaning repairs this failure, and containment serves as the free alternative between the two.

\subsection{Recalibration and combiner}

To determine whether the raw scores could be improved after the fact, each estimator was recalibrated with Platt scaling \citep{platt1999probabilistic} and with isotonic regression \citep{zadrozny2002transforming}. Platt scaling fits a logistic regression on the logit of the confidence, with the confidence clipped to $[0.0001, 0.9999]$ so that the logit is defined, while isotonic regression fits a non-decreasing step function. Additionally, two logistic-regression combiners were fit on the raw signals: one on verbalized confidence, token probability, and exact agreement, and one with NLI agreement in place of exact agreement. Every map and combiner was fit on the 489 calibration questions and evaluated once on the 952 test questions, so that no question used to fit a map was also used to score it. Both recalibration maps are monotone; as a result, they can change calibration but cannot meaningfully improve how well an estimator ranks correct answers above incorrect ones.

\subsection{Evaluation metrics}

Performance was evaluated using four measures. ECE \citep{naeini2015obtaining} measures calibration and was computed with 10 equal-width confidence bins, using the binned form of \citet{guo2017calibration}:
\begin{equation}
\text{ECE} = \sum_{m=1}^{M} \frac{|B_m|}{n}\,\big|\,\text{acc}(B_m) - \text{conf}(B_m)\,\big|,
\end{equation}
where $B_m$ is the set of answers in bin $m$, $n$ is the number of answers, and $M = 10$. The Brier score, the mean squared difference between confidence and correctness, reflects both calibration and ranking. The area under the ROC curve (AUROC) measures how well confidence ranks correct answers above incorrect ones, where 0.5 is chance. Finally, selective answering was evaluated by accepting answers in order of decreasing confidence and reporting the accuracy of the accepted answers at 50\% and 80\% coverage, alongside the accuracy of accepting every answer, which reflects the accept-or-abstain decision directly.

For every metric, 95\% bootstrap confidence intervals were computed from 1,000 resamples of the test questions. When two agreement variants were compared, the bootstrap was paired, so that both variants were evaluated on the same resampled questions; an interval for the difference that contains zero indicates that the difference is not significant. No correction for multiple comparisons was applied.

\section{Results}

Table~\ref{tab:main} presents the calibration, ranking, and selective-answering results for all six estimators on the 952 test questions, grouped by model size. Accuracy of the greedy answer rose with model size, from 27.9\% for 2B to 46.7\% for 4B and 60.3\% for 9B.

\begin{table}[t]
  \caption{Main results on the 952 test questions. Accept-all accuracy is 27.9\% (2B), 46.7\% (4B), and 60.3\% (9B). ``Acc@50\%'' is the accuracy of the 50\% most confident answers. CIs are 95\% bootstrap percentile intervals over test questions (1,000 resamples). The best value for each model is shown in bold.}
  \label{tab:main}
  \centering
  \footnotesize
  \setlength{\tabcolsep}{4pt}
  \begin{tabular}{llcccccc}
    \toprule
    Model & Estimator & ECE $\downarrow$ & ECE 95\% CI & Brier $\downarrow$ & AUROC $\uparrow$ & AUROC 95\% CI & Acc@50\% $\uparrow$ \\
    \midrule
    2B & Verbalized              & 0.679 & [0.650, 0.706] & 0.661 & 0.593 & [0.567, 0.620] & 0.311 \\
       & Token prob (geo-mean)   & 0.272 & [0.248, 0.294] & 0.211 & \textbf{0.863} & [0.837, 0.888] & \textbf{0.498} \\
       & Sequence prob           & 0.076 & [0.057, 0.100] & 0.141 & 0.840 & [0.810, 0.869] & 0.468 \\
       & Agreement (exact)       & 0.061 & [0.048, 0.090] & 0.142 & 0.817 & [0.784, 0.848] & 0.450 \\
       & Agreement (containment) & \textbf{0.055} & [0.041, 0.080] & \textbf{0.138} & 0.828 & [0.798, 0.860] & 0.460 \\
       & Agreement (NLI)         & 0.056 & [0.043, 0.084] & 0.141 & 0.821 & [0.788, 0.852] & 0.454 \\
    \midrule
    4B & Verbalized              & 0.510 & [0.477, 0.540] & 0.501 & 0.650 & [0.622, 0.677] & 0.544 \\
       & Token prob (geo-mean)   & 0.222 & [0.195, 0.246] & 0.202 & 0.885 & [0.863, 0.904] & 0.767 \\
       & Sequence prob           & 0.095 & [0.072, 0.120] & 0.146 & \textbf{0.890} & [0.868, 0.909] & 0.771 \\
       & Agreement (exact)       & 0.065 & [0.050, 0.093] & 0.142 & 0.879 & [0.856, 0.902] & 0.767 \\
       & Agreement (containment) & \textbf{0.041} & [0.031, 0.070] & \textbf{0.134} & 0.886 & [0.863, 0.907] & \textbf{0.779} \\
       & Agreement (NLI)         & 0.043 & [0.032, 0.072] & 0.138 & 0.883 & [0.861, 0.904] & 0.767 \\
    \midrule
    9B & Verbalized              & 0.366 & [0.332, 0.393] & 0.361 & 0.672 & [0.643, 0.701] & 0.700 \\
       & Token prob (geo-mean)   & 0.176 & [0.151, 0.200] & 0.183 & 0.880 & [0.855, 0.901] & 0.868 \\
       & Sequence prob           & 0.101 & [0.083, 0.127] & 0.145 & 0.887 & [0.863, 0.906] & 0.878 \\
       & Agreement (exact)       & 0.045 & [0.033, 0.072] & 0.134 & 0.885 & [0.862, 0.907] & 0.901 \\
       & Agreement (containment) & \textbf{0.041} & [0.028, 0.066] & \textbf{0.125} & \textbf{0.894} & [0.872, 0.915] & \textbf{0.912} \\
       & Agreement (NLI)         & 0.042 & [0.031, 0.068] & 0.128 & 0.891 & [0.869, 0.912] & 0.910 \\
    \bottomrule
  \end{tabular}
\end{table}

\begin{figure}[t]
  \centering
  \includegraphics[width=\linewidth]{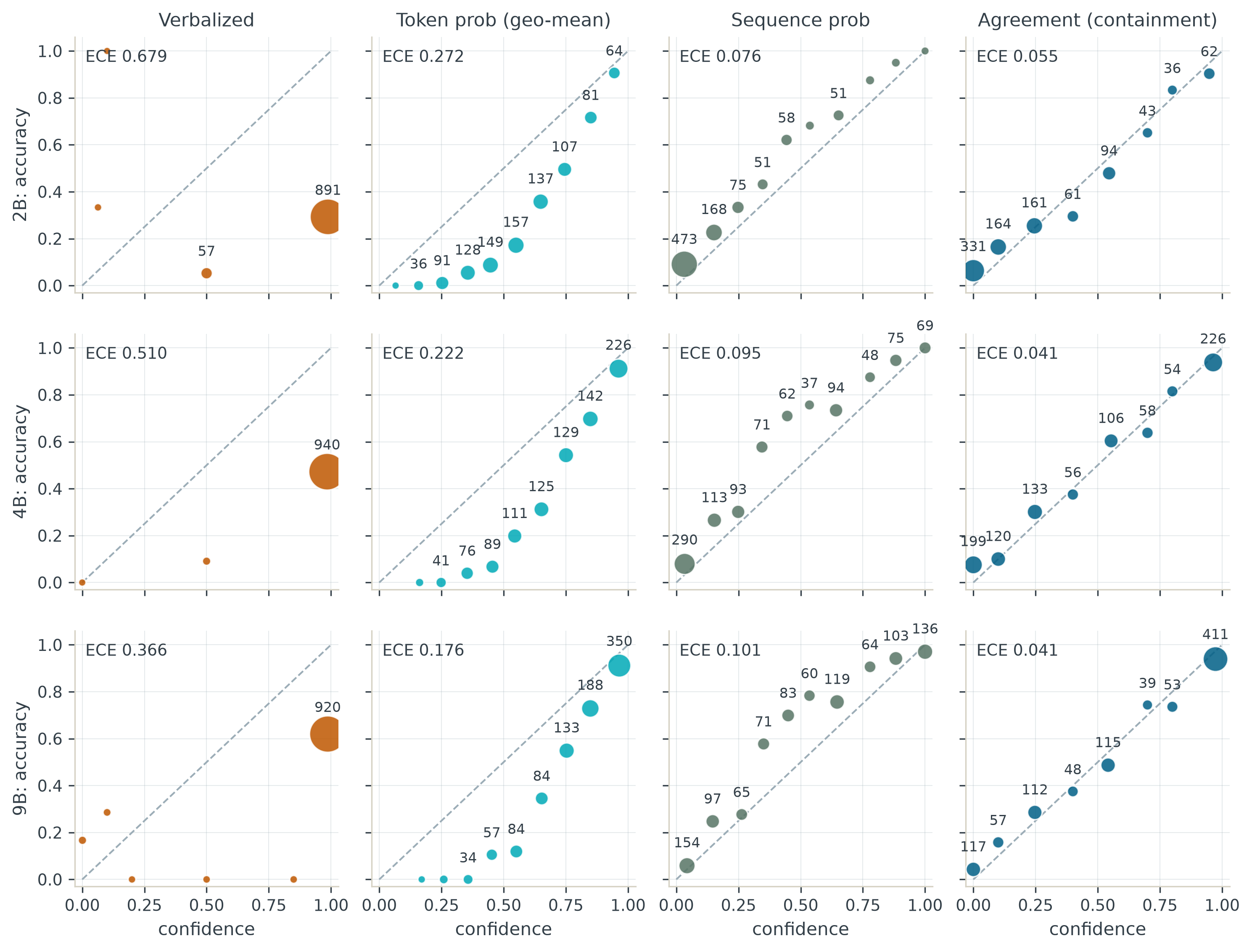}
  \caption{Reliability diagrams on the test questions (10 equal-width bins; one dot per non-empty bin, with area proportional to the number of answers, and counts shown for bins with at least 25). Rows: 2B, 4B, 9B. Columns: verbalized, token probability, sequence probability, and containment agreement. The dashed line is perfect calibration.}
  \label{fig:reliability}
\end{figure}

Verbalized confidence carried very little signal. All three models stated a confidence of 95 or higher on nearly every test question (2B: 891 of 952; 4B: 940 of 952; 9B: 920 of 952), so only two or three bins of the reliability diagram are populated (Figure~\ref{fig:reliability}). As a result, ECE ranged from 0.37 to 0.68, and AUROC was only 0.59 to 0.67, which is only modestly better than chance.

The computed signals ranked and calibrated far better. Token probability (geometric mean) ranked well, with AUROC of 0.86 to 0.89, but it was overconfident and fell below the diagonal (Figure~\ref{fig:reliability}), with ECE of 0.18 to 0.27. The full sequence probability, which penalizes longer answers, was better calibrated (ECE 0.08 to 0.10) but slightly underconfident. Sampling agreement had the lowest ECE of any estimator (0.041 to 0.065), and the containment variant produced the lowest ECE and Brier score at every model size. Additionally, calibration and ranking did not always agree: at 4B, sequence probability had the highest AUROC (0.890) but more than twice the ECE of containment agreement (0.095 versus 0.041). This is partly because agreement takes only 11 distinct values (0, 0.1, \ldots, 1), which suits the binned ECE but limits how finely it can rank answers.

\begin{figure}[t]
  \centering
  \includegraphics[width=\linewidth]{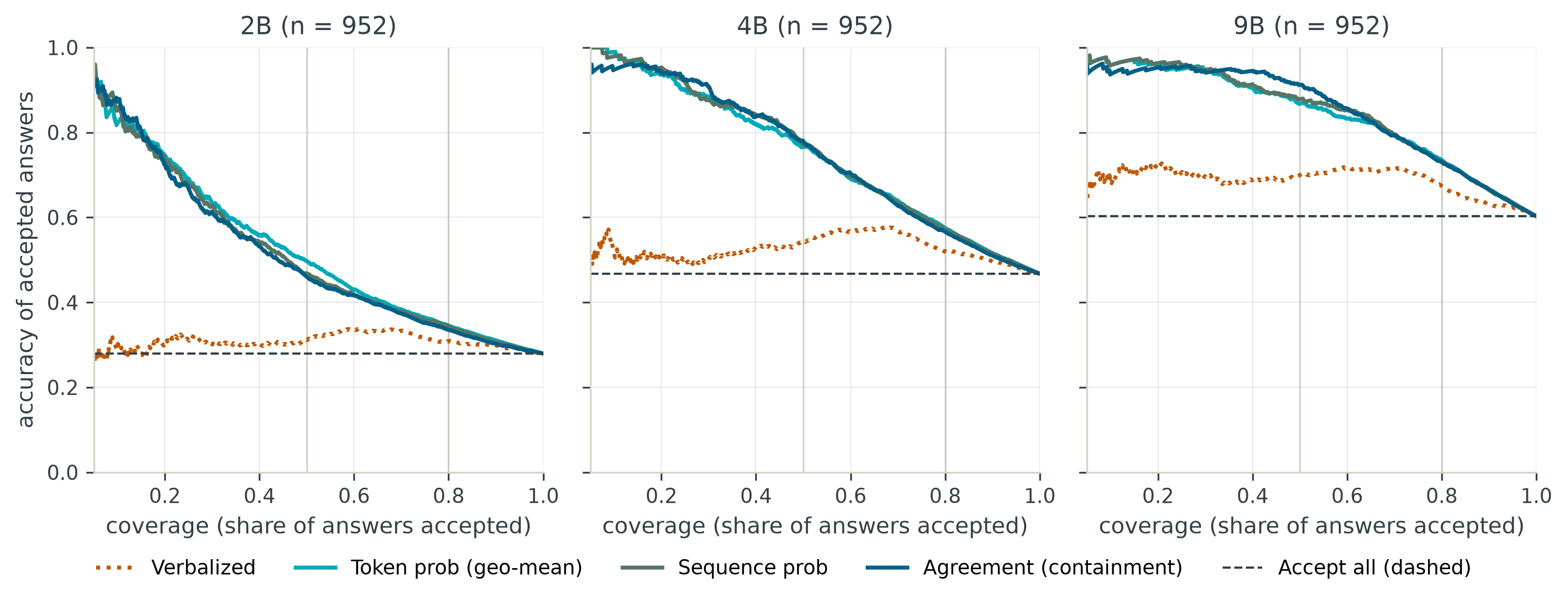}
  \caption{Accuracy of accepted answers versus the share of answers accepted on the test questions (952 per model; curves start at 5\% coverage, below which they are very noisy). Answers are accepted in order of decreasing confidence. The dashed line is the accuracy of accepting every answer, and the grey vertical lines mark 50\% and 80\% coverage.}
  \label{fig:coverage}
\end{figure}

Accepting only the 50\% most confident answers raised accuracy substantially with every computed signal (Figure~\ref{fig:coverage}, Table~\ref{tab:main}). For 4B, accuracy rose from 46.7\% to between 76.7\% and 77.9\%, compared with 54.4\% for verbalized confidence, and for 9B it rose from 60.3\% to between 86.8\% and 91.2\%, compared with 70.0\%. Overall, the computed signals improved accuracy by 17 to 31 percentage points at 50\% coverage, whereas verbalized confidence improved it by only 3 to 10 points. At 80\% coverage, however, the gains shrink considerably (4B: 56.2\% to 57.5\% versus 52.0\% for verbalized confidence; 9B: 72.3\% to 73.5\% versus 67.3\%), which shows that the benefit of abstaining is concentrated in the most confident answers.

To determine whether matching sampled answers by meaning offers any advantage over cheaper string matching, the three agreement variants were compared directly. NLI-based matching fixed the failure it was designed to address: the share of correct answers assigned an agreement of 0 fell from 10.5\% to 8.6\% for 2B, from 4.5\% to 2.9\% for 4B, and from 1.7\% to 0.9\% for 9B. However, in a paired bootstrap, NLI was not significantly better than exact matching on either ECE or AUROC for any model (for example, 4B ECE reduction 0.022, 95\% CI $[-0.001, 0.034]$), and it was not significantly different from whole-word containment for any model (for example, 9B ECE difference $0.000$, 95\% CI $[-0.020, 0.014]$). Containment, in turn, ranked answers significantly better than exact matching for 2B (AUROC $+0.012$, 95\% CI $[0.001, 0.023]$) and 9B ($+0.009$, $[0.001, 0.017]$). Both of the looser matching rules also have a cost: they increase the share of wrong answers that receive an agreement of at least 0.8 (4B: 3.7\% for exact, 4.7\% for containment, and 5.1\% for NLI; 9B: 7.9\%, 10.3\%, and 10.1\%), which means they sometimes merge distinct answers. As a result, containment is recommended as the default, as it performs as well as NLI without requiring an additional model.

\begin{table}[t]
  \caption{ECE on the test questions before and after recalibration fit on the 489 calibration questions.}
  \label{tab:recal}
  \centering
  \small
  \setlength{\tabcolsep}{4pt}
  \begin{tabular}{lccccccccc}
    \toprule
    & \multicolumn{3}{c}{2B} & \multicolumn{3}{c}{4B} & \multicolumn{3}{c}{9B} \\
    \cmidrule(lr){2-4} \cmidrule(lr){5-7} \cmidrule(lr){8-10}
    Estimator & Before & Platt & Isotonic & Before & Platt & Isotonic & Before & Platt & Isotonic \\
    \midrule
    Verbalized              & 0.679 & 0.006 & 0.006 & 0.510 & 0.022 & 0.022 & 0.366 & 0.031 & 0.008 \\
    Token prob (geo-mean)   & 0.272 & 0.027 & 0.034 & 0.222 & 0.049 & 0.045 & 0.176 & 0.072 & 0.030 \\
    Sequence prob           & 0.076 & 0.033 & 0.034 & 0.095 & 0.044 & 0.035 & 0.101 & 0.072 & 0.022 \\
    Agreement (exact)       & 0.061 & 0.077 & 0.024 & 0.065 & 0.088 & 0.039 & 0.045 & 0.089 & 0.014 \\
    Agreement (containment) & 0.055 & 0.078 & 0.030 & 0.041 & 0.088 & 0.050 & 0.041 & 0.071 & 0.034 \\
    Agreement (NLI)         & 0.056 & 0.069 & 0.032 & 0.043 & 0.075 & 0.046 & 0.042 & 0.064 & 0.016 \\
    \bottomrule
  \end{tabular}
\end{table}

Table~\ref{tab:recal} presents the ECE of each estimator before and after recalibration. Recalibration removed most of the calibration error of verbalized confidence (for example, from 0.679 to 0.006 for 2B); however, because the recalibration maps are monotone, it could not improve verbalized confidence's ranking, which remained the worst of any estimator. Isotonic regression brought ECE to 0.05 or below for every estimator, but for the agreement scores it was roughly neutral rather than consistently helpful: it lowered their ECE for 2B and 9B and for exact agreement at 4B, but raised it slightly for containment and NLI agreement at 4B (containment from 0.041 to 0.050). Platt scaling, by contrast, made every agreement score worse. A plausible but untested explanation is that the logit transform must clip the discrete agreement values of 0 and 1, which places a large share of the calibration questions at extreme values. Finally, the logistic-regression combiner reached Brier scores of 0.130 for 2B, 0.134 for 4B, and 0.126 for 9B with exact agreement (0.123 for 9B with NLI agreement), with ECE of 0.03 to 0.05. Compared with the best raw single estimator, containment agreement (Brier 0.138, 0.134, and 0.125), the combiner was somewhat better for 2B and essentially tied for 4B and 9B, so combining signals adds little beyond agreement.

\section{Analysis and discussion}

To examine what the confident tail contains, the answers with an exact agreement of at least 0.8 were analyzed for each model. Precision in this high-agreement bucket was 91.2\% for 2B (7 wrong of 80), 91.9\% for 4B (19 wrong of 235), and 92.7\% for 9B (30 wrong of 409), which indicates that a larger model places far more of its answers in the confident bucket without lowering their precision. The errors that remain are largely genuine and plausible near-misses, such as \textit{Atonement} for \textit{The Duchess}, Puccini for Verdi, and James Bond for Jason Bourne, all from the 4B model. Sampling agreement cannot detect these errors, because the model gives the same wrong answer consistently.

To determine how much of this confident tail reflects label or matcher artifacts rather than model errors, the 20 highest-confidence ``wrong'' answers on the test questions were audited by hand for the 4B and 2B models, ranked by exact agreement, then verbalized confidence, then token probability. Of these 40 answers, 4 (10\%) were actually correct: three from 4B (Hawaii for the Sandwich Islands, Trapezoid where the gold alias is Trapezium, and Smoking where the gold answer is ``Tobacco or alcohol'') and one from 2B (``Every 10 years'' versus ``Every ten years''). Correcting the three 4B answers raised precision in its high-agreement bucket from 91.9\% to 93.2\%, while the corrected 2B answer fell outside the bucket, which left its precision at 91.2\%. As a result, the random 100-answer validation (99\% agreement) understates the label noise in the confident tail, and the reported accuracy and calibration are slightly pessimistic in exactly the region where calibration claims matter most.

At the other end of the scale, exact agreement assigned some correct answers a score of 0, because the samples differed from the greedy answer only in surface form. For example, the 4B model correctly answered ``Harrow'' to a question about an English public school, but none of its ten samples matched that string exactly. This affected 10.5\% of correct answers for 2B, 4.5\% for 4B, and 1.7\% for 9B, and it is the failure that the containment and NLI variants were designed to repair.

Finally, the trends across model sizes were consistent. Accuracy rose from 27.9\% (2B) to 46.7\% (4B) to 60.3\% (9B), and verbalized confidence improved with size (ECE 0.68, 0.51, and 0.37; AUROC 0.59, 0.65, and 0.67) but remained far worse than every computed estimator. The smallest model also failed to provide a parseable confidence far more often (83 of 1,441 replies for 2B, compared with 7 of 1,441 for 9B). By contrast, the computed estimators ranked answers well at every size (AUROC 0.82 to 0.89), which suggests that the information needed to separate correct answers from incorrect ones is present even in the smallest model, but is not expressed in what the model states. Because the three checkpoints also differ in quantization, these trends should be read as the combined effect of size and quantization rather than size alone.

\section{Limitations}

To begin with, all of the models come from a single family (Qwen3.5) and the evaluation covers a single task (closed-book trivia), so the results may not transfer to other model families, other domains, long-form answers, or larger models. Additionally, the three sizes use different quantization schemes (8-bit for 2B, 4-bit for 4B, and OptiQ 4-bit for 9B), so any effect of model size is confounded with quantization.

Correctness was determined from TriviaQA's gold aliases and a rule-based matcher, which agreed with human labels on 99 of 100 randomly sampled answers; however, that validation covered only 4B answers. Aliases are expanded only for answers that are Wikipedia entities, so surface variants of other answers (for example, ``Every 10 years'' versus ``Every ten years'') can be marked wrong. Furthermore, the audit showed that 10\% of the highest-confidence ``errors'' were actually correct, so raw accuracy and ECE are somewhat pessimistic in that region. The main tables were not corrected, because the audit covers only that tail and only the 4B and 2B models, and a partial correction would be biased toward the audited answers.

Each estimator also relied on a single prompt, and the verbalized-confidence prompt was neither tuned nor given few-shot examples, so a better prompt may improve the verbalized baseline. Sampling agreement was measured with a single setting of ten samples at temperature 1.0, and the effect of more samples or a different temperature was not tested. ECE depends on the choice of bins, and agreement takes only 11 distinct values, which means its ECE and AUROC can disagree; both are therefore reported with bootstrap intervals. The recalibration maps and combiners were fit on a single split of 489 questions without cross-validation, which is small, and isotonic regression in particular may overfit. The explanation offered for Platt scaling's poor performance on agreement scores, logit clipping of the values 0 and 1, was not tested. The NLI model was not tuned for short answers and sometimes merges distinct answers, and no other NLI models were evaluated. The paired comparisons between agreement variants were not corrected for multiple comparisons, and some significant intervals lie close to zero, so they should be read as small effects. Finally, accuracy was reported against coverage, but the cost of a wrong answer relative to an abstention in a real application was not considered.

\section{Conclusion}

This study demonstrates that, for small models, what the model says about its own confidence is the least useful signal. The Qwen3.5 models stated a confidence of 95 or 100 on almost every question, and verbalized confidence ranked correct and incorrect answers only modestly better than chance; recalibration repaired its calibration error but could not repair its ranking. By contrast, scores computed from the model's own probabilities and from the agreement among its own samples were far better calibrated and far better at ranking at every model size, and allowing the model to abstain on its least confident half of the questions raised accuracy from 46.7\% to between 76.7\% and 77.9\% for 4B and from 60.3\% to between 86.8\% and 91.2\% for 9B. Meaning-based (NLI) answer matching fixed a real failure of exact string matching, but whole-word containment performed just as well at no additional cost. Ultimately, sampling agreement with whole-word containment is recommended as the default confidence estimator for small models in closed-book question answering.

Ideally, these findings will help developers of on-device applications decide when a small model should answer and when it should defer. Future work could test other model families and larger models, other domains, sampling settings, and prompts tuned for verbalized confidence.

\bibliographystyle{plainnat}
\bibliography{references}

\end{document}